\documentclass[11pt]{article}
\usepackage[a4paper,margin=2.5cm]{geometry}
\usepackage[T1]{fontenc}
\usepackage[utf8]{inputenc}
\usepackage{lmodern}
\usepackage{microtype}
\usepackage{amsmath,amssymb}
\usepackage{booktabs}
\usepackage{tabularx}
\usepackage{graphicx}
\usepackage{xcolor}
\usepackage{caption}
\usepackage[numbers,sort&compress]{natbib}
\usepackage[colorlinks=true,linkcolor=blue!50!black,citecolor=blue!50!black,urlcolor=blue!50!black]{hyperref}

\newcommand{\fl}{FennecLens}
\newcommand{\fs}{FennecSeg}
\newcommand{\ts}{TotalSegmentator}
\newcommand{\MI}{M{+}I}

\title{\fl: Open Estimation of Age, Sex, Height and Weight from CT}
\author{Mohammed El Amine Mokhtari \qquad Nour Islam Mokhtari \\[6pt]
{\normalsize PYCAD} \\[2pt]
{\normalsize\texttt{mohammed@pycad.co} \quad \texttt{nourislam@pycad.co}}}
\date{}

\begin{document}
\maketitle

\begin{abstract}
\noindent Age, sex, height and weight are needed to interpret CT, but they are often missing or wrong in image
headers, and the best published estimators are trained on private scans. We present \fl{}, an estimator trained only
on openly licensed CT: 5,752 adult CTs from 12 public datasets. It combines anatomical measurements from automatic
segmentations with an ImageNet-pretrained 2D network that reads front and side projections of the scan, and it answers ``unknown'' when
the scan lacks the anatomy an estimate needs or its confidence is low. After development in which each dataset was
held out in turn, we froze the configuration and scored it once on 1,991 mostly whole-body PET/CT scans from four public
collections it had never seen, answering every scan. Mean absolute errors were 5.2~years for age, 4.4~cm for height and 5.0~kg for weight, and sex was
correct for 99.2\% of scans. Combining measurements and images helped weight and sex on the test, but the learned
combination was unstable for weight in development. Weight was
underestimated by about 12~kg above 100~kg. On 1,514 partial scans cut from 380 test scans, the
rules kept sex answers 99.5--100\% correct and withheld weight where the anatomy was missing, but height, which has
no such rule, worsened to 7.7~cm on pelvis-only scans (released system, whose weight and height rule was chosen after
the test). On public datasets shared with published models trained on far more
private data, our errors were mixed for height, equal or larger for sex and larger for age and weight. Code and weights are open under
Apache-2.0.

\end{abstract}

\paragraph{Correction in version 2.} Version~1 counted some development CTs more than once. LIDC-IDRI has one row
per radiologist's nodule drawing (2,131 rows for 264 CTs), CT Lymph Nodes lists 25 CTs under both an abdominal and a
mediastinal identifier (176 rows for 151 CTs), and one TotalSegmentator image is published as three cases. Counted
once each, the development set has 5,752 CTs from 5,449 people, not 7,646 scans from 5,476 people. Only age and sex
labels were repeated, so all weight and height results are unchanged. We re-scored the existing development
estimates for age and sex with each CT counted once (measurement model: age 7.15 to 7.46~years, sex 90.2\% to
88.4\%); this version reports those numbers. All models, including the released ones, were trained on the table
with the repeats. Retraining the measurement models without them changed the unseen-dataset age error by
$-0.17$~years (95\% CI $-0.23$ to $-0.12$) and the sex error by $+0.03$ points ($-0.30$ to $+0.37$); the image model
was not retrained. The locked external test is unaffected as a test of the frozen system: none of its 1,991 scans
repeats another test scan or a development CT, and its results are unchanged.

\section{Introduction}

CT images carry far more information about the patient than the clinical question that led to the scan. Four basic
attributes---age, sex, height and weight---are needed again and again when CT is reused. Size-specific dose
estimates and contrast or drug dosing depend on body size. Organ volumes, muscle area and bone density are only
meaningful relative to age, sex and body size. Large research datasets need plausibility checks and curation. In
practice these attributes are often missing, removed by de-identification, or wrong in DICOM headers:
self-reported weight and height are off by more than 10\% in a few percent of patients~\cite{blum2019}, and our own
audit of public headers found impossible values such as a weight of 1~kg or a height of 0.89~m. Estimating them
from the image itself is therefore useful.

Two recent models set the state of the art. \ts{} body statistics~\cite{wasserthal2026} is a 3D ResNet-10
trained on 57,291 CT examinations from one hospital; on an external set of 54 public scans it reached mean absolute
errors of 5.17~years for age, 4.45~kg for weight and 4.05~cm for height, and an F1 score of 0.971 for sex. A
projection-image ensemble by Kikuchi et al.~\cite{kikuchi2026} was trained on 128,621 CT examinations from nine
Japanese hospitals; it reached 3.57~years, 2.59~cm, 3.40~kg and 99.7\% sex accuracy on a held-out hospital, and
3.76~years, 4.97~cm, 3.63~kg and 99.2\% on a German public cohort, with further results on an Italian cohort and
the AutoPET scans. Both are trained on private data that others
cannot obtain, and both trained models are licensed for non-commercial or research use only. Earlier work estimated
single attributes from scout images, single slices or dose reports, mostly at one site and without external
testing~\cite{ichikawa2021,ichikawa2023,ichikawaS2024,demircioglu2023,carrion2026}; some of it found that simple
body-size measurements rival deep networks for weight~\cite{ichikawaS2024,schenkl2025}.

Three gaps remain. First, there is no estimator whose code, weights and training data may all be used, inspected
and retrained by anyone, including for commercial use. Second, testing on unseen data is thin: external tests so
far are one set of 54 scans or a few cohorts, and, as far as their reports describe, none was run under a configuration fixed before testing. Error on
unseen data is the number a user of a public model will actually experience. Third, published models always
answer, even when the scan does not show the anatomy an estimate needs, such as weight from a chest-only scan.

This paper makes five contributions.
\begin{enumerate}
\item \textbf{An open model.} Measurement-based estimators for age, sex, height and weight, plus a projection-image
model, trained only on 5,752 openly licensed public CT scans (the image model starts from ImageNet-pretrained
weights), with code, weights and measurement definitions under the Apache-2.0 licence.
\item \textbf{An external testing protocol.} Leave-one-dataset-out development across 12 datasets, then a one-time locked external
test on 1,991 PET/CT scans from four unseen collections, with the configuration fixed beforehand.
Choices made after the test are labelled as such. We compare with the published models on the public scans they
reported, using their published numbers, including where we lose.
\item \textbf{Failure modes and fixes.} Trees do not extrapolate body weight across datasets, which a robust linear
base fixes. Sex estimates fail on scans without chest or pelvis. Weight and height degrade on partial scans. On the
same open data, measurements and images are complementary: their errors lean in opposite directions, so combining
them helps.
\item \textbf{Answering ``unknown''.} Each estimate is given only when the scan covers the anatomy it needs and the
model is confident, with rules fixed on training data; it is tested on partial scans cut from the external test scans.
\item \textbf{A label set.} Age, sex, height and weight for 6,733 public adult CT scans (all development scans and the test scans other than FDG-PET-CT-Lesions), with provenance, licence
per source and fixed splits, so that future models can be compared on identical data.
\end{enumerate}

\section{Related work}

\paragraph{Age and sex from CT.} Deep networks estimate age from thorax-abdomen CT with an external mean absolute
error of 6.5~years~\cite{kerber2023}, lung age from chest CT~\cite{zuo2026}, and multi-organ ``ageing clocks'' from
chest CT trained on public data~\cite{sato2026}; demographic attributes can also be probed from CT
foundation-model embeddings~\cite{zheng2024}. Explainable CT measures of muscle, fat, calcium, bone and organs
predict longevity rather than chronological age~\cite{pickhardt2025}. Forensic medicine uses the same anatomy we
measure, but on single regions: costal cartilage~\cite{lu2023}, the clavicle~\cite{wesp2024,venema2026}, the pubic
symphysis~\cite{zhou2026}, and the pelvis and skull for sex~\cite{cao2021,kondou2023,tormena2026}. On body MRI, networks reach
2.5~years and 0.8~kg within a single cohort, without external testing~\cite{langner2020}. Normative charts built
from automatic CT segmentations describe how organ volume and density change with age~\cite{wachinger2026,kikuchiJJR2026}.

\paragraph{Weight, height and BMI from CT.} Scout-image networks estimate weight with errors of 2.75--4.77~kg at
single sites~\cite{ichikawa2021,ichikawa2023,okabayashi2026}; trees on dose reports reach 2.8--3.1~kg at one centre
and 3.2--4.4~kg across scanners~\cite{ichikawaH2024,ichikawaH2026}. Single-slice areas~\cite{geraghty2003,zopfs2020,ichikawaS2024},
training-free tissue volume times density~\cite{schenkl2025}, and image plus tabular fusion~\cite{carrion2026}
have also been used. Stature from long bones is a forensic classic, with a femur-based standard error of
3.9~cm~\cite{kira2023}, but classic equations fail on new populations~\cite{zhang2020}.

\paragraph{Generalisation and selective prediction.} Models degrade at new sites~\cite{zech2018,yu2022}, and
domain-generalisation methods rarely beat plain training when held-out domains are honest~\cite{gulrajani2020,koh2021}.
Selective prediction trades coverage for error~\cite{geifman2017}; in medical imaging it is used to refer uncertain
cases~\cite{leibig2017,dvijotham2023}, and simple confidence and input checks are strong
baselines~\cite{jaeger2023,vasiliuk2023}. We are not aware of prior work that withholds an estimate on the basis of the
anatomy a scan covers.

\paragraph{Trees and extrapolation.} Tree ensembles cannot predict beyond the range of their training targets. A
linear model with a forest or boosted trees on the residual is the standard fix~\cite{zhang2019ref,shi2018}; we use
it for weight.

\section{Data}
\label{sec:data}

\paragraph{Sources and licences.} Only openly licensed public data were used: CC~BY 3.0 or 4.0, which allow
commercial use with attribution. Licences were checked per series, because some collections mix licences and the
same images can be CC~BY on one host and non-commercial on another. Non-commercial and controlled-access sources
were excluded, among them CT-RATE, AbdomenAtlas, INSPECT, the AutoPET part of ENHANCE.PET and head-and-neck
collections now under controlled access. For ENHANCE.PET~\cite{ferrara2026}, whose licence is set per site, only
the Leipzig and Careggi sites (CC~BY~4.0) were used. Most collections are hosted by The Cancer Imaging
Archive~\cite{clark2013}. Table~\ref{tab:data} lists every dataset with its licence and DOI.

\begin{table}[t]
\centering
\caption{Datasets (adults, $\geq$18 years). Scans (each CT counted once; corrected in version~2), people, and scans with a label per target. The top block is used
for development and training; the bottom block is the external test set, never used in training or
development.}
\label{tab:data}
\footnotesize
\setlength{\tabcolsep}{3pt}
\resizebox{\linewidth}{!}{%
\begin{tabular}{@{}lllrrrrrr@{}}
\toprule
Dataset & Licence & DOI & Scans & People & Age & Sex & Weight & Height \\
\midrule
TotalSegmentator v3.0.0 & CC BY 4.0 & 10.5281/zenodo.22688904 & 1,645 & 1,645 & 1,633 & 1,644 & -- & -- \\
LIDC-IDRI & CC BY 3.0 & 10.7937/K9/TCIA.2015.LO9QL9SX & 264 & 264 & 187 & 264 & -- & -- \\
EAY131 (NCI-MATCH) & CC BY 4.0 & 10.7937/c5ke-yx42 & 2,085 & 1,832 & 1,979 & 2,038 & 92 & 55 \\
ENHANCE.PET (Leipzig, Careggi) & CC BY 4.0 & 10.1038/s41597-026-07218-y & 583 & 583 & 583 & 583 & 582 & 580 \\
Mediastinal-Lymph-Node-SEG & CC BY 4.0 & 10.7937/qvaz-ja09 & 513 & 513 & -- & 513 & 462 & 225 \\
Colorectal-Liver-Metastases & CC BY 4.0 & 10.7937/QXK2-QG03 & 197 & 197 & 195 & 197 & -- & -- \\
CT Lymph Nodes & CC BY 3.0 & 10.7937/K9/TCIA.2015.AQIIDCNM & 151 & 151 & 150 & 151 & -- & -- \\
CPTAC-PDA & CC BY 4.0 & 10.7937/K9/TCIA.2018.SC20FO18 & 138 & 88 & 137 & 138 & -- & -- \\
Spinal-Multiple-Myeloma-SEG & CC BY 4.0 & 10.7937/k4qv-hh78 & 67 & 67 & 67 & 67 & -- & -- \\
Spine-Mets-CT-SEG & CC BY 4.0 & 10.7937/kh36-ds04 & 55 & 55 & 55 & 55 & 55 & 55 \\
Adrenal-ACC-Ki67-Seg & CC BY 4.0 & 10.7937/1fpg-vm46 & 53 & 53 & 39 & 53 & 3 & 2 \\
HCC-TACE-Seg & CC BY 4.0 & 10.7937/TCIA.5FNA-0924 & 1 & 1 & 1 & 1 & -- & -- \\
\textbf{Development total} & & & \textbf{5,752} & \textbf{5,449} & \textbf{5,026} & \textbf{5,704} & \textbf{1,194} & \textbf{917} \\
\midrule
FDG-PET-CT-Lesions (defaced) & CC BY 4.0$^{a}$ & 10.7937/gkr0-xv29 & 1,010 & 896 & 1,010 & 1,004 & 1,010 & 869 \\
PSMA-PET-CT-Lesions & CC BY 4.0 & 10.7937/R7EP-3X37 & 597 & 378 & 597 & 597 & 597 & 310 \\
NSCLC Radiogenomics & CC BY 3.0 & 10.7937/K9/TCIA.2017.7hs46erv & 198 & 198 & 191 & 184 & 198 & 179 \\
ACRIN-NSCLC-FDG-PET & CC BY 3.0 & 10.7937/tcia.2019.30ilqfcl & 186 & 186 & 166 & 181 & 186 & 97 \\
\textbf{External test total} & & & \textbf{1,991} & \textbf{1,658} & \textbf{1,964} & \textbf{1,966} & \textbf{1,991} & \textbf{1,455} \\
\bottomrule
\end{tabular}}

\smallskip
\raggedright\scriptsize $^{a}$ Licence stated by TCIA for the defaced copy. The same studies are distributed as CC
BY-NC within ENHANCE.PET (AutoPET part). We used the TCIA copy as a test set only; no model in this paper was
trained on it, and its labels are not redistributed.
\end{table}

\paragraph{Labels.} Labels are the values published with each dataset: the TotalSegmentator metadata table; the
DICOM PatientAge, PatientSex, PatientWeight and PatientSize fields; for PET/CT, the weight and height stored in the
PET series of the same study, which PET requires for standardised uptake values; and the clinical tables published
with ENHANCE.PET and Spine-Mets-CT-SEG. For Spine-Mets-CT-SEG the clinical table disagrees with the DICOM header for
one case (male, 64~years in the header; female, 80~years in the table); we use the table, because only it
reproduces the published description of the 54 scans used by \ts{}~\cite{wasserthal2026}. In the development data,
no person with several scans showed a change in weight or height, which suggests that these labels are often
recorded once per patient rather than per scan; in the external test data they are per scan (below).

\paragraph{Repeated CTs (corrected in version 2).} Our development table had one row per series entry, and in two
collections an entry is not a CT. LIDC-IDRI stores each radiologist's nodule drawing as its own series, which gave
2,131 rows for 264 CTs (up to 48 rows for one CT); CT Lymph Nodes lists 25 CTs under both an abdominal and a
mediastinal identifier (176 rows for 151 CTs), and 18 of these pairs fell in different cross-validation folds. Three
TotalSegmentator cases (s2107, s2109, s2110) are the same image file published three times, with different ages
(64, 66 and 64), and count as one CT. Rows were matched by identical measurements and confirmed by file size and
checksum. Version~1 reported 7,646 scans from 5,476 people; Table~\ref{tab:data}
now counts each CT once. The repeated rows carry age and sex but no weight or height. The models were trained on the
table with the repeats; the development results in Section~\ref{sec:res-dev} are the existing estimates re-scored
with each CT counted once, keeping the first row of each CT.

\paragraph{Label audit.} Records were checked with fixed ranges: weight 30--250~kg, height 1.30--2.20~m and age
$\leq$105~years. Two further checks compared weights with body-size estimates (cross-validated estimates of an
earlier measurement model). First, a record whose height was out of range and whose weight also disagreed with the
estimates was treated as corrupt and dropped; this happened once. Second, every weight above 100~kg was checked
against the estimates to tell real heavy patients from pounds typed as kilograms; all of them, up to 172--183~kg,
agreed and were kept. Model estimates thus touched the labels only through this one corrupt record. In the 278 people with several CTs there was no sex
conflict. The audit was first run on an earlier version of the development table (7,357 rows), and
the same rules were applied when the table was extended. Eight labels were removed (weights of 1 and 10.5~kg, one corrupt
record, heights of 0.89 and 1.00~m, and ages of 115--118~years). On the external test set the same rules removed
one height and no weight. We also reviewed by eye the 31 most confident sex errors of an earlier model (one per person), in two passes
(projections, then axial slices). In one person (one LIDC-IDRI CT, counted as 8 scans in version~1) the label was possibly wrong: female in the header, with
no breast tissue and estimated male on every scan. Ten were scans with little or no trunk anatomy (for example a
knee, a foot, a head, or a 20~cm slab of the upper abdomen), 14 showed anatomy agreeing with the label (real model
errors: 12 of them on the chest wall, breasts read as male or a male chest read as female), and 6 could not be
decided. The coverage and confidence rule withholds 9 of the 10 partial-scan errors. This was not a radiologist's
reading.

\paragraph{Adults only.} Children are rare in these collections (282 CTs, mostly from one dataset), and an earlier
model trained with them gave errors of decades on children from unseen datasets. This study and the released model
are restricted to adults.

\paragraph{External test set.} Four PET/CT collections with weight in the PET header were downloaded and measured
after development and kept apart: FDG-PET-CT-Lesions~\cite{gatidis2022}, PSMA-PET-CT-Lesions, NSCLC
Radiogenomics~\cite{bakr2018} and ACRIN-NSCLC-FDG-PET (Table~\ref{tab:data}, bottom). Only their CT series were
used. These are mostly whole-body scans from skull base to mid-thigh: 95\% cover both chest and abdomen. Compared
with the development labels, the test population is older (mean age 64.4 vs 59.2~years), taller (172.8 vs
170.4~cm), heavier (79.7 vs 76.4~kg) and more often male (71\% vs 52\% of scans with a sex label); PSMA-PET-CT-Lesions
contains only men. In the test data, PET-header heights cluster at round values (16\% are exactly 170 or 180~cm),
and 36 of the 124 people with more than one scan have different heights recorded for different scans; we kept these
labels as published.

\paragraph{Overlap with the segmentation training data.} The \fs{} segmentation models~\cite{fennecseg2026} that
produce our measurements were trained partly on TotalSegmentator, ENHANCE.PET (Leipzig, Careggi) and
Spine-Mets-CT-SEG scans. The demographic labels were never used to train them, but
masks may be slightly better on those scans than on others. None of the external test collections was used to
train any segmentation model. The segmentation training data are CC~BY~4.0 collections (the
TotalSegmentator dataset with its published labels, the Leipzig and Careggi sites of ENHANCE.PET, and
Spine-Mets-CT-SEG), with a per-dataset licence record published with the models~\cite{fennecseg2026}; no output of
the TotalSegmentator software was used for training.

\section{Methods}
\label{sec:methods}

\begin{figure}[t]
\centering
\includegraphics[width=\linewidth]{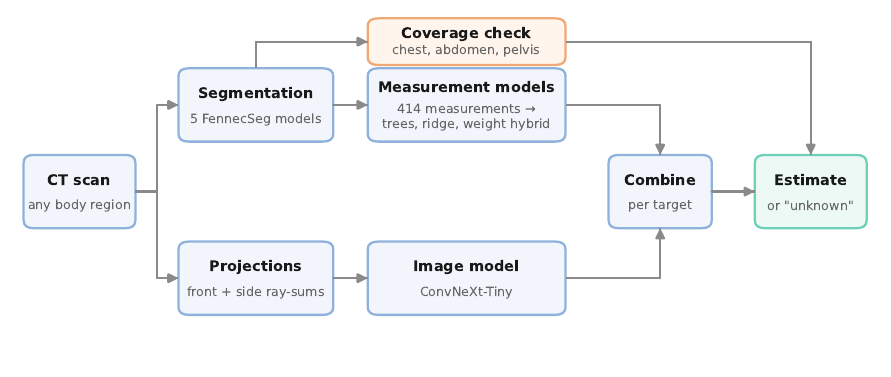}
\caption{Overview of \fl. The measurement branch and the image branch are trained on the same open data. The
coverage check uses the segmentation masks to decide whether the scan shows the chest, abdomen and pelvis; with a
confidence cut-off for age and sex, it decides whether the final estimate per target is a value or ``unknown''.}
\label{fig:pipeline}
\end{figure}

Figure~\ref{fig:pipeline} gives an overview. Each scan is segmented; the masks give anatomical measurements and a
coverage check; the CT also gives two projection images; separate estimators work from the measurements and from
the images; their estimates are combined per target and withheld when the coverage or confidence rules fail.

\subsection{Measurements}

Each scan is turned to a standard orientation, resampled to 1.5~mm voxels and segmented with five free \fs{}
models~\cite{fennecseg2026}: abdominal organs (14 structures), thoracic organs and lung lobes (7), vertebrae (26),
skeleton (11) and muscles (10). For every structure we compute its volume, the mean and standard deviation of its
attenuation, the mean attenuation of its core (the mask shrunk by one voxel), its extent along the body axis, and a
flag for whether it touches the edge of the scan (and so may be cut); for the femurs, humeri and clavicles we also
measure the length along the bone's main axis. Five whole-body measurements complete the set: body volume, fat and
soft-tissue volume, scan length and body width. Masks are used as the segmentation models return them, with each
model's own post-processing and no further cleaning, so a stray mask fragment can lengthen a structure's extent or
set its edge flag. This gives 414 measurements per scan (spine 151, abdominal organs 84, skeleton 72, muscles 60,
thorax 42, whole body 5; not every statistic is kept for every structure); missing structures are left missing. The dataset of origin is never an input.

\subsection{Measurement estimators (M)}

For each target we train several ``members'' on the measurements:
\begin{itemize}
\item \textbf{trees}: gradient-boosted regression trees (scikit-learn \texttt{HistGradientBoosting}~\cite{pedregosa2011};
600 iterations, learning rate 0.05, absolute-error loss), or a boosted classifier for sex (400 iterations);
\item \textbf{ridge}: ridge regression on standardised measurements, with median imputation, missing-value flags
and values clipped to $\pm$5 standard deviations so that it cannot run away on unusual scans; log target for weight
and height; an L2 logistic regression (``logit'') for sex;
\item \textbf{weight base (``phys'')}: a robust linear model (Huber loss, log target) on a small set of physical
measurements: mean body cross-section, fat and soft-tissue cross-section, body width, fat fraction, and liver and
heart volume when the organ is whole;
\item \textbf{hybrid}: a linear base (the weight base for weight, ridge for age and height) plus trees fitted on its
residual.
\end{itemize}
Trees cannot predict beyond the range of the targets they were trained on~\cite{zhang2019ref,shi2018}; the linear
base of the hybrid can, which matters for weight (Section~\ref{sec:res-dev}). All members are exported as plain
numbers (tree arrays and linear coefficients in JSON) and run without any machine-learning library.

Members are combined by a ``stacker'' fitted on estimates the members made for data they did not see: a weighted
average with weights inversely proportional to each member's error (``avg''), non-negative least
squares~\cite{breiman1996} (``nnls'') or logistic regression on the members' logits for sex, or boosted trees on the
measurements plus the member estimates (``tree''). To keep these inner estimates honest, the training datasets are
split into up to four groups of whole datasets, and each group is estimated by members trained on the other groups.
The inner estimates are thus themselves unseen-dataset estimates, which is what the stacker meets at test time.
Table~\ref{tab:variants} lists the systems reported in this paper.

\begin{table}[t]
\centering
\caption{Systems reported in this paper.}
\label{tab:variants}
\small
\begin{tabular}{@{}>{\raggedright\arraybackslash}p{0.2\linewidth}>{\raggedright\arraybackslash}p{0.53\linewidth}>{\raggedright\arraybackslash}p{0.19\linewidth}@{}}
\toprule
Name & What it is & Status \\
\midrule
M & Measurement model: per target, the frozen member or stacker of Section~4.6 & pre-specified, secondary \\
I & Image model (ConvNeXt-Tiny on projections) & pre-specified \\
\MI & Stacker over the measurement members and the image model (weight: hybrid and image only) & pre-specified, primary \\
Equal average & Mean of the M and I estimates (released for weight and height; also shown for age and sex in development) & post hoc \\
Trees, ridge, phys, hybrid & Individual measurement members (Section~4.2) & components \\
Baselines & Training median or majority sex; one-input weight model & post hoc \\
\bottomrule
\end{tabular}
\end{table}

\subsection{Image estimator (I)}

\begin{figure}[t]
\centering
\includegraphics[width=0.85\linewidth]{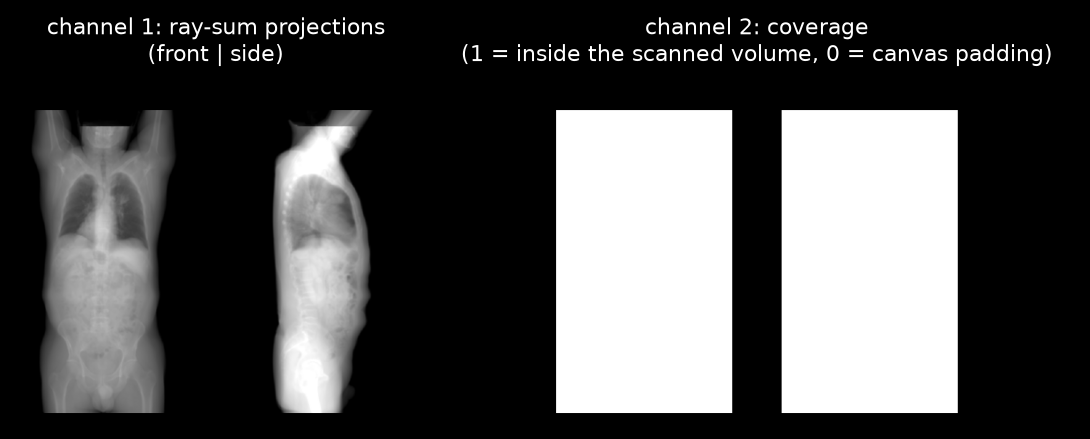}
\caption{Input of the image model for one training scan (ENHANCE.PET, Leipzig, neck to upper thigh, CC~BY 4.0).
Channel 1: front and side ray-sum projections side by side; channel 2: where the scan has data (white) versus canvas
padding (black). The full input is $768\times512$ pixels at 2.5~mm per pixel (1.92~m tall), the same physical scale
for every scan; here it is cropped to the scanned region plus a thin band of padding. For a scan that covers less of
the body the white region is smaller, which tells the model that missing anatomy was not scanned rather than absent.}
\label{fig:proj}
\end{figure}

From the CT we compute a front and a side parallel projection by summing attenuation along each ray~\cite{siddon1985},
with $\mu = 0.019\,\text{mm}^{-1}\times(1+\text{HU}/1000)$ and negative values set to zero. Absolute values are kept
and nothing is rescaled, so body size and thickness carry the weight and height signal. A body mask removes the
scanner table, so that the model cannot recognise a hospital by its table. The two views are placed side by side
in one channel of a $768\times512$ canvas at 2.5~mm per pixel (1.92~m by 1.28~m); a second channel marks where the
scan has data, so that ``not scanned'' differs from ``no tissue'' (Figure~\ref{fig:proj}). The idea of a scale-preserving
projection follows Kikuchi et al.~\cite{kikuchi2026}; our code was written independently and uses none of their code
or weights.

The network is a ConvNeXt-Tiny~\cite{liu2022} initialised from ImageNet-1k~\cite{deng2009} weights published under
the Apache-2.0 licence, with one multitask head for the four targets (Huber loss on standardised age, weight and
height, binary cross-entropy for sex, each masked when the label is missing). Training used AdamW (learning rate
$10^{-4}$, weight decay 0.05), one warm-up epoch and a cosine schedule, at most 20 epochs with early stopping after
5 epochs without improvement on a 10\% person-level validation split, an effective batch of 32, mixed precision and
seed 42. Augmentation was a head--feet shift of up to 5\% of the canvas and a left--right mirror of the front view.

We also trained a volumetric model, a 3D ResNet-10~\cite{he2016} from scratch on a 4~mm copy of the CT. In
development it was clearly worse than the projection model for weight and about equal for height (and, in version~1, which counted repeated CTs, also for age and sex)
(Section~\ref{sec:res-dev}), at a much higher cost, and was dropped.

\subsection{Combining measurements and image (\MI)}

The image estimate enters the stacker as one more member. For the training scans, its estimates come from
leave-one-dataset-out image models, so, like the measurement members' inner estimates, they are estimates for a
dataset the model had not seen; this held for all but one of the 5,752 development CTs (a dataset with a single
scan, estimated by cross-validation grouped by person). The stacker therefore cannot learn to trust the image more
than it deserves on new data. Only the image outputs are used, not its internal
features.

\subsection{Answering ``unknown''}

Coverage is read from the segmentation volumes: the chest is covered when both upper lung lobes are at least
400~ml, the abdomen when the liver is at least 500~ml and at least one kidney more than 50~ml, and the pelvis when
both hip bones are at least 150~ml and the sacrum at least 80~ml. Confidence is the distance of the calibrated
probability from 0.5 for sex, and for the other targets the width of a normalised split-conformal
interval~\cite{lei2018}, in which a separate tree model predicts the size of each scan's error. All cut-offs are
fixed on the inner (training) estimates: the confidence cut-off is the value above which 80\% of the training scans
would be answered. Nothing about the answering rules is tuned on held-out data.

\subsection{Protocol}
\label{sec:protocol}

\paragraph{Development.} All choices were made with leave-one-dataset-out testing: each dataset with at least 20
labelled scans was held out in turn and the models, stackers, calibration and cut-offs were fitted on the other
datasets only. People never cross between training and test. As a secondary measure we used 5-fold
cross-validation grouped by person, in which test people come from datasets seen in training.

\paragraph{Frozen configuration.} Before any scan of the external test set was scored, the final configuration was
written into the development log (15 December 2026) and not changed afterwards. The log was committed to the
project's version control together with the first test results (16 December), so the order of events rests on our
own records rather than on an independent registration; its frozen-configuration section is released with the data. The configuration was:
\begin{itemize}
\item weight: the hybrid member alone, answered only when chest and abdomen are covered;
\item height: the nnls stacker over the measurement members, always answered (secondary rule, reported
alongside: answered only when the chest or pelvis is covered);
\item age: the nnls stacker, answered only when the chest or pelvis is covered and the confidence is above the
training cut-off;
\item sex: the weighted average of the trees and logistic members, answered when the confidence is above the
training cut-off (primary rule, used for all reported sex results; secondary rule: and chest or pelvis covered);
\item \MI: the nnls stacker over the measurement members plus the image member for weight (hybrid and image), height
and age, and the weighted average including the image for sex, with the same answering rules;
\item the image model: trained as described in Section~4.3.
\end{itemize}
All models were then trained once on all 7,646 rows of the development table (5,752 CTs; see Section~\ref{sec:data}) and scored once on the 1,991 PET/CT scans of the
external test set. The full system (\MI) is the primary result, because combining the two branches was the
plan from the start and the stacker can give the image member as little weight as the inner estimates justify. The
\MI{} stacker itself was not scored in development before the freeze (the image models were trained only shortly
before it), so this choice was not checked on unseen datasets in advance; we scored it afterwards
(Section~\ref{sec:res-dev}). Because of that, the measurement model alone (M) is reported as a
pre-specified secondary result, and it is also the part that runs without a GPU. Anything chosen after the test is
reported as post hoc. We call this a locked external test: the data are retrospective public collections, held out
from all development.

\paragraph{Comparison with published models.} We did not obtain, run or retrain the published models, and none of
their code, weights or outputs was used. We compare with the numbers they report on public scans that we can also
score, with our models trained without those datasets: Spine-Mets-CT-SEG for \ts{} body
statistics~\cite{wasserthal2026}, and the Leipzig and Careggi sites of ENHANCE.PET for Kikuchi et
al.~\cite{kikuchi2026}. The \ts{} paper reports 54 of the 55 public Spine-Mets-CT-SEG patients without saying which
one was left out; two subsets of our 55 reproduce its published sex and age description exactly, and we report
both. These are comparisons of reported numbers on the same public scans, not paired per-scan tests. Both datasets were
part of our development data, so our numbers on them are leave-one-dataset-out estimates of the frozen measurement
model (the \MI{} stacker was fitted only for the final test); they are unseen by the model that made them, but these
datasets influenced design choices, which favours us.

\paragraph{Partial-scan test.} Almost every external test scan covers chest, abdomen and pelvis, so the ``unknown''
rules were also tested on partial scans cut from them. This test was designed after the external results were known,
but its design was fixed before any cut was scored. We
drew 380 test people with all four labels and full coverage, one scan each (100 each from FDG-PET-CT-Lesions,
PSMA-PET-CT-Lesions and NSCLC Radiogenomics, and all 80 eligible from ACRIN-NSCLC-FDG-PET).
Each scan was cut at vertebral levels found on the whole scan: chest (top of T1 to bottom of T12), abdomen (top of
T10 to bottom of L5), pelvis (top of L5 to 60~mm below the sacrum) and chest--abdomen (top of T1 to bottom of L5); median lengths were 309, 266,
233 and 465~mm.
Each cut was then processed as a new scan, exactly as the released software processes any scan: segmented by all
models, measured and projected. It was scored with the frozen answering rules, with the measurement model (M), with
the pre-specified combination (its external-test stacker weights) and with the released system (post-hoc rule). Six cuts (three chest and three chest--abdomen) were
skipped because T1 was not found. The same 380 whole scans are the reference; scored the same way, they reproduced the
frozen external-test estimates exactly.

\paragraph{Statistics.} We report mean absolute error (MAE), mean signed error (bias, estimate minus label) and
Pearson's $r$ for age, weight and height, and accuracy and F1 (male as positive) for sex. For the external test,
95\% confidence intervals come from 2,000 bootstrap resamples of people. Differences between models on the same
scans are tested with a paired bootstrap of the per-scan error difference (resampling people) and, for sex, with
McNemar's exact test. Because errors differ between collections, we also give the range over the four collections
and a two-level bootstrap interval (resampling collections, then people within them), which is closer to the
uncertainty for a new collection. For answering ``unknown'' we report the
share answered and the error among answered scans.

\section{Results}

\subsection{Development on unseen datasets}
\label{sec:res-dev}

Table~\ref{tab:dev} gives the leave-one-dataset-out errors of the frozen measurement choices. Every method beat
guessing the training median by a wide margin. The chosen stackers improved on trees alone for every target,
modestly for age, height and sex and strongly for weight.

\begin{table}[t]
\centering
\caption{Development: errors on datasets held out from training (leave-one-dataset-out), measurement model (M). The
baseline answers the training median (or the majority sex). Each CT counted once (version~2; age and sex re-scored, models not retrained).}
\label{tab:dev}
\small
\begin{tabular}{@{}lrrrrr@{}}
\toprule
Target & Held-out scans (datasets) & Baseline & Trees & Frozen choice & Choice \\
\midrule
Weight (kg) & 1,191 (4) & 14.07 & 10.07 & \textbf{5.84} & hybrid \\
Height (cm) & 915 (4) & 7.15 & 5.08 & \textbf{4.98} & nnls stacker \\
Age (years) & 5,025 (10) & 10.81 & 7.80 & \textbf{7.46} & nnls stacker \\
Sex (accuracy) & 5,703 (11) & 51.0\% & 87.5\% & \textbf{88.4\%} & weighted average \\
\bottomrule
\end{tabular}
\end{table}

\paragraph{Trees do not extrapolate weight.} Trees alone had an unseen-dataset weight error of 10.07~kg, with a bias
of +8.9~kg on ENHANCE.PET: they cannot follow a dataset whose patients are lighter or heavier than those they were
trained on. The hybrid, whose linear base follows body size beyond the training range, reduced the error to 5.84~kg
($r=0.88$; same 1,191 scans), the ENHANCE.PET bias to +0.2~kg, and the error for the 106 patients above 100~kg from
19.8 to 9.2~kg. For height, a linear base made things worse on unseen datasets in an earlier version of the
pipeline (6.4 to 10.7~cm), so height stays with the stacker.

\paragraph{Measurements versus images in development.} Table~\ref{tab:methods} compares the methods on the same
scans. On unseen datasets the frozen measurement model was more accurate than the projection model for weight (5.84
vs 7.58~kg), height (4.98 vs 6.29~cm) and age (7.46 vs 8.73~years), and about equal for sex (88.4\% vs 87.6\%). The
3D network was clearly worse for weight (8.48~kg) and about equal to the projection model for height (its age and
sex scores were not re-scored for version~2).
Within datasets seen in training (5-fold cross-validation grouped by person, same folds), the measurement model was
also ahead (4.65 vs 4.92~kg, 4.02 vs 4.64~cm, 6.97 vs 8.04~years, 91.9\% vs 90.8\%), and it lost less when the
dataset was new for weight, height and age (1.2~kg, 1.0~cm and 0.5~years, against 2.7~kg, 1.7~cm and 0.7~years for
the projection model), though slightly more for sex (3.5 against 3.2 points). In
development, an equal average of the two did not help weight, height or age but raised sex accuracy to 90.6\%.

\paragraph{The pre-specified combination in development.} The \MI{} stacker had not been scored in development
before the freeze; we scored it afterwards with the frozen code (Table~\ref{tab:methods}). It improved age slightly
(7.33 vs 7.46~years) and sex (90.5\% vs 88.4\%), made height slightly worse (5.20 vs 4.98~cm) and made weight
clearly worse (7.73 vs 5.84~kg). The weight failure came from one round: with ENHANCE.PET held out, only three
datasets with at least 20 weight labels remained to fit the stacker, it gave the image member a weight of 0.88, and the image model
overestimated ENHANCE.PET (by 11.9~kg at Careggi). On the external test, where the stacker was fitted on all four
such datasets, it gave the image 0.32 and the combination helped. A fixed equal average of the two branches did not
have this problem (5.92~kg overall, 7.68~kg at Careggi; Table~\ref{tab:methods}). The learned combination is
therefore fragile when few datasets with the label are available to fit it, and our choice of \MI{} as the primary system was not supported by
development data for weight and height. These are development results; on the external test the image model was
ahead for weight and equal for sex (Section~\ref{sec:res-prosp}).

\begin{table}[t]
\centering
\caption{Development: methods compared (external test collections excluded). Unseen: leave-one-dataset-out,
same scans for projection, M and average; seen: 5-fold cross-validation grouped by person, same folds for both
models but slightly different scan counts (see note). \MI{}: the
pre-specified combination, scored after the external test with the frozen code. Average: equal average of projection
and M. Mean absolute error; sex: accuracy. Bold: best per row among unseen-dataset
results. Each CT counted once (version~2; age and sex re-scored, models not retrained).}
\label{tab:methods}
\small
\setlength{\tabcolsep}{4pt}
\begin{tabular}{@{}lrrrrrrrr@{}}
\toprule
 & \multicolumn{6}{c}{Unseen datasets} & \multicolumn{2}{c}{Seen datasets} \\
\cmidrule(lr){2-7}\cmidrule(l){8-9}
Target & $n$ & Projection & 3D & M (frozen) & \MI{} & Average & Projection & M (frozen) \\
\midrule
Weight (kg) & 1,191 & 7.58 & 8.48 & \textbf{5.84} & 7.73 & 5.92 & 4.92 & 4.65 \\
Height (cm) & 915 & 6.29 & 6.26 & \textbf{4.98} & 5.20 & 5.05 & 4.64 & 4.02 \\
Age (years) & 5,025 & 8.73 & 8.64$^{\dagger}$ & 7.46 & \textbf{7.33} & 7.48 & 8.04 & 6.97 \\
Sex (\%) & 5,703 & 87.6 & 89.9$^{\dagger}$ & 88.4 & 90.5 & \textbf{90.6} & 90.8 & 91.9 \\
\bottomrule
\end{tabular}

\smallskip
\raggedright\scriptsize The 3D network was scored with the same protocol in a separate run on 11 of the datasets
($n$ 1,136 for weight and 860 for height), so its column is not on exactly the same scans. $^{\dagger}$Not re-scored: counts the repeated CTs of version~1
(the per-scan 3D estimates were not kept on this machine). Seen-dataset $n$: 1,139, 862, 5,026 and 5,689.
\end{table}

\begin{figure}[t]
\centering
\includegraphics[width=\linewidth]{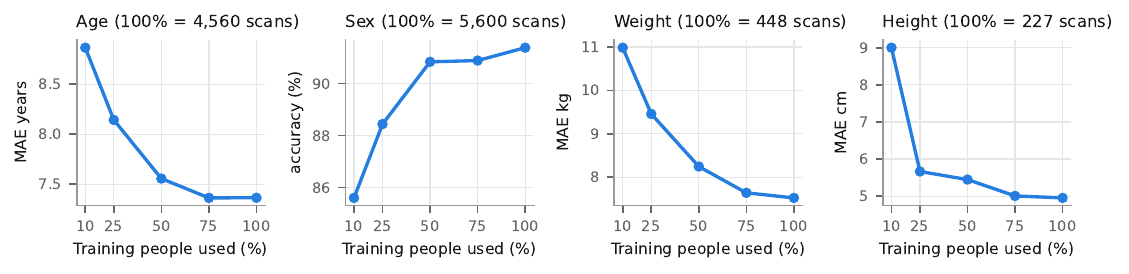}
\caption{Learning curves of the trees (earlier, smaller version of the adult table, 5-fold cross-validation grouped
by person; each point is trained on a nested subset of the training people and scored on the same test folds). Not
recomputed for version~2: that table also counted the repeated LIDC-IDRI and CT Lymph Nodes rows.}
\label{fig:lc}
\end{figure}

\paragraph{Learning curves.} Figure~\ref{fig:lc} shows learning curves of the trees on an earlier, smaller version of
the adult table (cross-validation grouped by person, nested subsets of training people). Age error fell from 8.9 to
7.4~years and sex accuracy rose from 85.6\% to 91.4\%, both flattening in the last quarter. Weight and height, with
only 448 and 227 labelled training scans in that table, improved steeply up to half of the data and only slightly
after that. The curves are within-dataset and from an earlier pipeline, so they say little about how much more data
would help on new datasets.

\subsection{Locked external test}
\label{sec:res-prosp}

\begin{figure}[t]
\centering
\includegraphics[width=\linewidth]{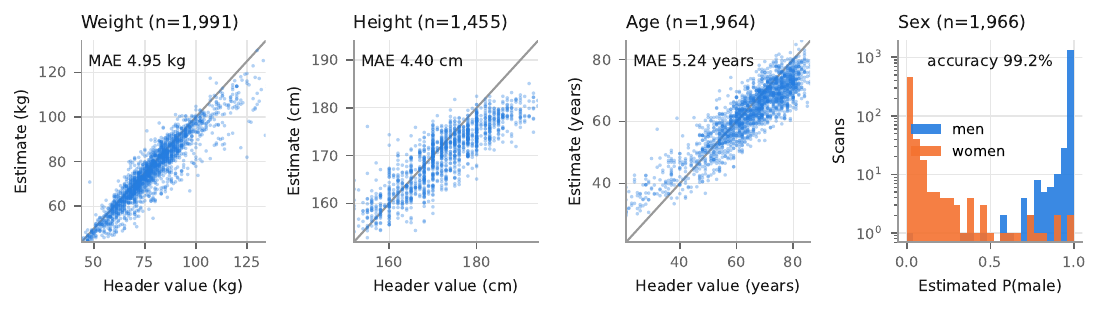}
\caption{External test, pre-specified \MI{} combination: estimates against the values in the PET header (grey
line: identity), and the estimated probability of male sex for men and women (log scale).}
\label{fig:scatter}
\end{figure}

Table~\ref{tab:prosp} gives the results of the one-time test on 1,991 PET/CT scans from four collections never
used in training, and Figure~\ref{fig:scatter} shows estimates against header values. The pre-specified
primary system, \MI{}, reached 4.95~kg for weight, 4.40~cm for height, 5.24~years for age and 99.2\% for sex.
Paired comparisons on the same scans (Table~\ref{tab:paired}) show that, against the measurement model alone, \MI{}
improved weight by 0.77~kg and sex by 1.2 points (26 scans corrected, 2 made wrong; McNemar $p<0.001$), made height
slightly worse (by 0.13~cm) and did not change age. The image model alone was ahead of the measurements for weight
(by 0.36~kg) and not significantly different for sex, but behind for height (0.60~cm) and age (1.67~years). So on
this test, unlike in development, the measurement model was not better than the image model for every target.

For comparison, guessing the training median gave errors of 13.4~kg, 7.9~cm and 11.0~years, and a single-input model
of weight from mean body cross-section gave 8.9~kg; body size alone thus accounts for about half of the improvement
over the median for weight, and the rest of the model for the other half.
The test set is 71\% male, so for sex we also report each class: \MI{} classified 99.7\% of men and 97.9\% of women
correctly (balanced accuracy 98.8\%; M 98.4\% and 97.0\%; I 99.9\% and 95.1\%). In practical terms, \MI{} estimated
weight within 10\% of the header value for 83\% of scans (M 79\%, I 77\%) and height within 5~cm for 64\% (M 65\%).

Errors differed between collections (Table~\ref{tab:paired}, last columns). For \MI{} the two-level interval, which
resamples collections as well as people, was 3.4--6.1~kg for weight, 4.1--4.7~cm for height and 4.5--5.5~years for
age, much wider for weight than the interval over people alone; with four collections it is only a rough guide to
performance on a new collection.

\begin{table}[t]
\centering
\caption{Locked external test on 1,991 PET/CT scans (configuration frozen before scoring; scored once). Mean absolute
error with 95\% bootstrap confidence interval over people, and bias. \MI{} is the primary pre-specified result and M
a pre-specified secondary result; the equal average of M and I was chosen after the test. Bold: best pre-specified
result. Baselines: the training median (majority sex), and a one-input weight model (robust linear fit of log weight
on log mean body cross-section, fitted on the development scans). Sex has no bias; ``--'': not applicable.}
\label{tab:prosp}
\small
\resizebox{\linewidth}{!}{%
\begin{tabular}{@{}lllll@{}}
\toprule
 & Weight (kg) & Height (cm) & Age (years) & Sex (\%) \\
 & $n=1{,}991$ & $n=1{,}455$ & $n=1{,}964$ & $n=1{,}966$ \\
\midrule
\multicolumn{5}{@{}l}{\emph{Mean absolute error (95\% CI); sex: accuracy}} \\
Measurements (M) & 5.72 (5.42--6.03) & \textbf{4.27} (4.06--4.50) & 5.28 (5.05--5.49) & 98.0 (97.2--98.7) \\
Image (I) & 5.36 (5.11--5.62) & 4.87 (4.66--5.10) & 6.94 (6.68--7.20) & 98.5 (98.0--99.0) \\
\MI{} (pre-specified) & \textbf{4.95} (4.66--5.24) & 4.40 (4.19--4.62) & \textbf{5.24} (5.02--5.46) & \textbf{99.2} (98.8--99.6) \\
Equal average, post hoc & 4.42 (4.18--4.70) & 4.02 (3.82--4.23) & -- & -- \\
\emph{Baselines, post hoc:} & & & & \\
\quad Training median / majority & 13.39 & 7.91 & 11.03 & 71.1 \\
\quad Body cross-section only & 8.87 & -- & -- & -- \\
\midrule
\multicolumn{5}{@{}l}{\emph{Bias (estimate minus label)}} \\
Measurements (M) & $-4.13$ & $-2.43$ & $-1.17$ & \\
Image (I) & $+1.13$ & $+1.26$ & $-3.75$ & \\
\MI{} (pre-specified) & $-3.34$ & $-2.63$ & $-1.91$ & \\
Equal average, post hoc & $-1.50$ & $-0.58$ & -- & \\
\bottomrule
\end{tabular}}
\end{table}

\begin{table}[t]
\centering
\caption{External test. Top: paired differences in error on the same scans (negative: the first model is better),
with 95\% bootstrap intervals over people; for sex, difference in the share of wrong answers (points) and McNemar's
exact test. Bottom: error per collection (lowest and highest of the four) and the two-level bootstrap interval,
which resamples collections and then people within them; with only four collections it is a rough guide, and it can
end below the worst collection because each resample averages several collections.}
\label{tab:paired}
\small
\begin{tabular}{@{}llll@{}}
\toprule
 & \MI{} minus M & I minus M & \MI{} minus I \\
\midrule
Weight (kg) & $-0.77$ ($-0.87$ to $-0.69$) & $-0.36$ ($-0.68$ to $-0.08$) & $-0.41$ ($-0.65$ to $-0.17$) \\
Height (cm) & $+0.13$ ($0.05$ to $0.20$) & $+0.60$ ($0.36$ to $0.84$) & $-0.47$ ($-0.68$ to $-0.27$) \\
Age (years) & $-0.04$ ($-0.11$ to $0.04$) & $+1.67$ ($1.40$ to $1.94$) & $-1.71$ ($-1.93$ to $-1.49$) \\
Sex (points) & $-1.22$, $p<0.001$ & $-0.56$, $p=0.19$ & $-0.66$, $p=0.03$ \\
\midrule
 & \MI{}: range over & \MI{}: two-level & M: range over \\
 & collections & interval & collections \\
\midrule
Weight (kg) & 3.42--6.26 & 3.39--6.07 & 3.79--7.43 \\
Height (cm) & 4.21--4.54 & 4.10--4.68 & 3.97--4.78 \\
Age (years) & 4.23--5.52 & 4.45--5.51 & 4.48--5.50 \\
Sex (\% wrong) & 0.3--2.2 & 0.3--1.6 & 0.5--4.4 \\
\bottomrule
\end{tabular}
\end{table}

\begin{figure}[t]
\centering
\includegraphics[width=\linewidth]{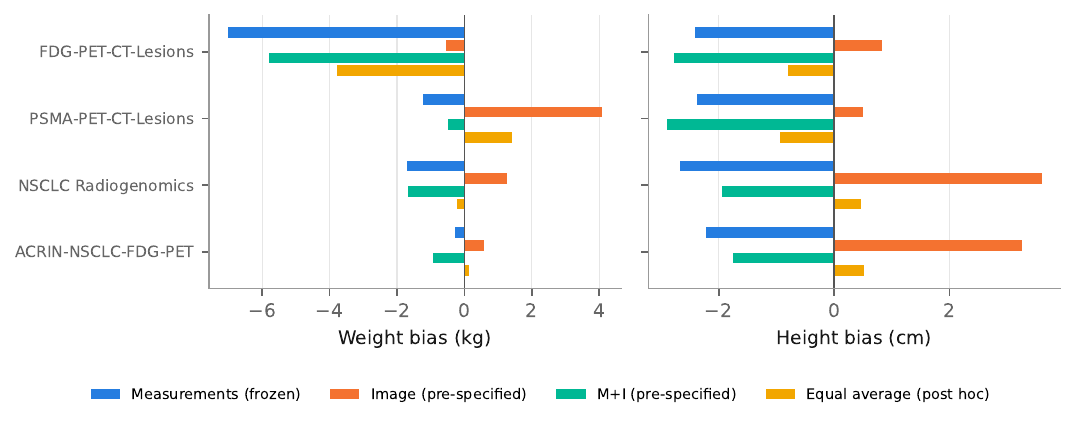}
\caption{Bias (estimate minus header value) per external test collection for weight and height. The measurement and
image branches lean in opposite directions, so combining them cancels part of each.}
\label{fig:bias}
\end{figure}

\paragraph{The two branches err in opposite directions.} The measurements underestimated weight and height
($-4.1$~kg, $-2.4$~cm) while the image model overestimated them ($+1.1$~kg, $+1.3$~cm), and the same pattern held in all four
collections for height and three of four for weight (Figure~\ref{fig:bias}). For sex, the image model was wrong on 29 scans and the measurements on
40, but both were wrong on only 5. This is why the combination helps. The fitted \MI{} weights trusted the
measurements more than the image for weight (0.67 vs 0.32), so the combination kept most of the measurements'
underestimate on FDG-PET-CT-Lesions ($-5.8$~kg). An equal average of the two, chosen after seeing these results,
cancelled more of it and reached 4.42~kg for weight and 4.02~cm for height (Table~\ref{tab:prosp}, last row of each block).
Because it was chosen after the test, it needs another unseen dataset to confirm it.

\paragraph{Per collection.} With \MI{}, weight errors were 3.42--3.73~kg on PSMA-PET-CT-Lesions, NSCLC
Radiogenomics and ACRIN-NSCLC-FDG-PET but 6.26~kg on FDG-PET-CT-Lesions, where the measurement branch underestimated
weight by 7.0~kg. On the same scans the trees member was unbiased (mean estimate 78.8~kg against 79.0~kg), whereas
in development the trees had failed the other way (+8.9~kg on ENHANCE.PET): no single weight model was unbiased on
every unseen dataset. Height errors were 4.21--4.54~cm, age errors 4.23--5.52~years and sex accuracy 97.8--99.7\%
across the four collections.

\paragraph{Height bias.} Height was underestimated in all four collections, by 2.6~cm on average with \MI{}
($-3.0$~cm in men, $-1.7$~cm in women). Part of this is shrinkage toward the training mean: the estimates rose by only
0.61~cm per centimetre of true height, and the test population was taller than the development population (172.8 vs
170.4~cm) and more often male (71\% vs 52\%). Applying this slope to the test heights (bias $\approx -(1-0.61)\times$ (true height
$-$ 170.4~cm), averaged over the test scans) predicts a bias of only $-0.9$~cm, so shrinkage explains about a third
of the underestimate; the rest is a constant offset whose cause we could not establish. Label noise in the header
heights (16\% are exactly 170 or 180~cm, and 36 of the 124 people with more than one test scan have different
heights recorded) does not explain it: on the 894 scans whose height is not a multiple of 5~cm and is consistent
within the person, the bias ($-2.65$~cm) and the slope (0.61) were unchanged. The same holds for weight: on the 1,556 scans
whose weight is not a multiple of 5~kg (22\% are), error and bias were 4.85 and $-3.32$~kg, against 4.95 and
$-3.34$~kg on all scans. Self-reported heights remain a possible
cause that we cannot test. The underestimate of large patients is also not an artefact of grouping by a noisy label:
grouped by the estimate instead, scans estimated above 100~kg were still 9.2~kg too low, and scans estimated above
185~cm 6.9~cm too low. Shrinkage shows clearly at the extremes (Table~\ref{tab:sub}): people above 100~kg were
underestimated by 11.9~kg, people taller than 185~cm by 10.7~cm, people younger than 40 overestimated by 9.6~years
and people older than 80 underestimated by 8.3~years. Regressing the label on the estimate gives calibration slopes of 1.03
for weight (intercept 1.1~kg), 1.21 for height and 1.15 for age (Pearson $r$ 0.92, 0.86 and 0.90): the height and
age estimates span too narrow a range, while the weight estimates are mostly offset downwards.

\begin{table}[t]
\centering
\caption{External test, pre-specified \MI{}: errors at the extremes of each target, and weight error by body-mass
index (scans with both weight and height).}
\label{tab:sub}
\small
\begin{tabular}{@{}llrrr@{}}
\toprule
Target & Group & $n$ & MAE & Bias \\
\midrule
Weight (kg) & $<$55 kg & 104 & 2.61 & $-0.99$ \\
 & 55--100 kg & 1,689 & 4.25 & $-2.49$ \\
 & $>$100 kg & 198 & 12.11 & $-11.90$ \\
Height (cm) & $<$160 cm & 121 & 4.11 & $+3.68$ \\
 & 160--185 cm & 1,215 & 3.81 & $-2.47$ \\
 & $>$185 cm & 119 & 10.69 & $-10.69$ \\
Age (years) & $<$40 & 127 & 9.76 & $+9.60$ \\
 & 40--80 & 1,697 & 4.64 & $-2.25$ \\
 & $>$80 & 140 & 8.42 & $-8.31$ \\
Weight by BMI & $<$25 & 592 & 3.83 & $-2.36$ \\
(kg/m$^2$) & 25--30 & 570 & 4.91 & $-3.15$ \\
 & 30--35 & 207 & 6.96 & $-6.01$ \\
 & $\geq$35 & 86 & 14.69 & $-13.98$ \\
\bottomrule
\end{tabular}
\end{table}

\subsection{Answering ``unknown''}
\label{sec:res-unknown}

\begin{figure}[t]
\centering
\includegraphics[width=\linewidth]{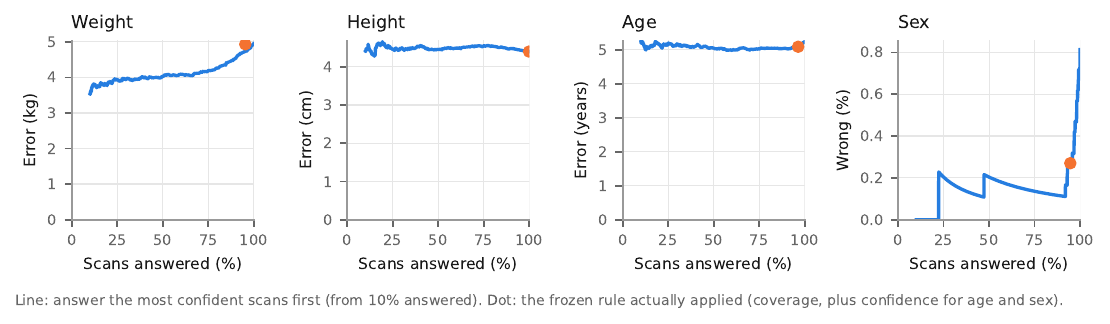}
\caption{External test, pre-specified \MI{}: error against the share of scans answered when the most confident
scans are answered first (line), and the frozen rule that was applied (dot; for weight and height, coverage
only). Each step in the sex panel is a single error among about 1,900 scans.}
\label{fig:rc}
\end{figure}

On the external test, the frozen rules withheld few answers because almost every scan covers chest and
abdomen: \MI{} answered 95.3\% of scans for weight (4.93~kg) and 96.4\% for age (5.09~years), and 94.6\% for sex,
with 99.7\% accuracy (F1 0.998) among those answered. Height is always answered; its secondary rule (chest or pelvis
covered) would have withheld 2 of 1,455 scans. Figure~\ref{fig:rc} shows the whole trade-off, with the frozen rules
marked. Compared with answering in random order, ranking by confidence clearly helped weight (area under the
risk--coverage curve 4.08 vs 4.95~kg) and sex (0.14 vs 0.82\% wrong), helped age only slightly (5.07 vs
5.24~years) and did not help height (4.43 vs 4.40~cm). The confidence cut-offs (age and sex; weight has a coverage rule only) were set to answer 80\% of training
scans, but 95--96\% of test scans passed them, because whole-body test scans are easier than the average development scan.

The rules matter more on partial scans. In development, where many scans cover one region only, the frozen rules
changed the unseen-dataset results of the measurement model as follows: sex error fell from 11.6\% to 2.1\% with
confidence alone (67\% answered) and to 1.0\% when chest or pelvis coverage was also required (56\% answered); age
error fell from 7.46 to 6.11~years (51\% answered); weight error from 5.84 to 5.11~kg (78\% answered, chest and
abdomen covered); and height error, under its secondary rule, from 4.98 to 4.83~cm (96\% answered). Split-conformal 90\% intervals covered 93--98\% of the true values on unseen datasets, but were too wide
(median width 32~years, 47~kg, 34~cm) to show to users. Their width is still useful as a ranking signal for weight, age and height, because it is set per scan by a
model of expected difficulty (sex is ranked by its calibrated probability instead); ranking worked for weight and sex,
barely for age and not for height (Figure~\ref{fig:rc}). The intervals are
wide because the difficulty model is fitted on unseen-dataset errors, which include the large dataset-level
biases described above.

\subsection{Partial scans}
\label{sec:res-crop}

Table~\ref{tab:crop} gives the partial-scan test. Chest--abdomen cuts were almost as good as whole scans
(0.6~kg, 0.9~cm and 0.4~years worse), and chest-only cuts still gave 6.45~kg and 4.71~cm over all scans. The sex rule worked on every kind of cut: among the answers given,
99.5--100\% were correct, against 72--90\% among those withheld, and it withheld half of the pelvis-only cuts and
12\% of the abdomen-only cuts. The age rule withheld nearly all abdomen-only cuts and two thirds of the pelvis-only
cuts, where the withheld estimates were clearly worse (8.58 vs 6.09~years). The weight rule withheld all but
one abdomen-only and all but two pelvis-only cuts, and 40\% of chest-only cuts; this was cautious, since the withheld
estimates were not worse than those given (chest 6.16 vs 6.64~kg, and 5.33~kg on abdomen-only cuts had they been
answered), although all were 1.0--2.3~kg worse than on the whole scan. Height has no coverage rule and was always answered; its error grew from
4.05~cm on whole scans to 5.77~cm on abdomen-only and 7.66~cm on pelvis-only cuts, and the measurement model alone
was worse still (7.73 and 9.22~cm, and 7.31~cm on chest--abdomen cuts).
The pre-specified combination, whose stacker was fitted on whole
scans, was slightly better than the released average for weight on chest and chest--abdomen cuts (5.99 vs 6.45~kg,
4.58 vs 4.99~kg) but clearly worse for height on partial cuts (6.25 vs 4.99~cm on chest--abdomen, 8.86 vs 7.66~cm on
pelvis), with a growing negative bias. The measurement model's large height error on chest--abdomen cuts (bias
$-6.4$~cm, against $-2.9$~cm on chest-only cuts) has a known cause: these cuts end just below L5 and so contain the
cut-off tops of the hip bones and hip muscles, whose short head-to-foot lengths the trees read as a short person,
whereas chest-only cuts lack these structures, which are then treated as missing. Replacing only the head-to-foot
lengths with those of the same person's whole scan removed most of the bias. Treating the length of any structure
that touches the scan border as missing would fix this; we found it after the test and did not apply it to any
reported number. Height therefore also needs a coverage rule. The cuts come from whole-body PET/CT and keep its acquisition and contrast,
so they are not the same as scans that were planned as partial.

\begin{table}[t]
\centering
\caption{Partial-scan test: 380 external test scans, each cut into four partial views and processed as new scans,
scored with the released system and the frozen answering rules. Ans.: share answered (\%). Given / withheld: MAE (sex:
accuracy, \%) of the estimates given and of those withheld. \MI{}: pre-specified combination, all scans. Height is always answered; M: measurement
model alone.
Dashes: one to three estimates given, too few to report.}
\label{tab:crop}
\small
\resizebox{\linewidth}{!}{%
\begin{tabular}{@{}lrrrrrrrrrrrrrr@{}}
\toprule
 & & \multicolumn{4}{c}{Weight (kg)} & \multicolumn{3}{c}{Age (years)} & \multicolumn{3}{c}{Sex (\% correct)} &
\multicolumn{3}{c}{Height (cm)} \\
\cmidrule(lr){3-6}\cmidrule(lr){7-9}\cmidrule(lr){10-12}\cmidrule(l){13-15}
Cut & $n$ & Ans. & Given & Withheld & \MI{} & Ans. & Given & Withheld & Ans. & Given & Withheld & Released & \MI{} & M \\
\midrule
Whole scan & 380 & 100 & 4.38 & -- & 4.55 & 97.6 & 4.77 & 7.57 & 94.7 & 100.0 & 90.0 & 4.05 & 4.37 & 4.37 \\
Chest--abdomen & 377 & 100 & 4.99 & -- & 4.58 & 98.1 & 5.20 & 7.66 & 95.5 & 100.0 & 82.4 & 4.99 & 6.25 & 7.31 \\
Chest & 377 & 60.5 & 6.64 & 6.16 & 5.99 & 94.2 & 5.96 & 6.16 & 93.4 & 100.0 & 80.0 & 4.71 & 5.22 & 5.21 \\
Abdomen & 380 & 0.3 & -- & 5.33 & 5.54 & 0.8 & -- & 5.80 & 87.6 & 100.0 & 72.3 & 5.77 & 6.69 & 7.73 \\
Pelvis & 380 & 0.5 & -- & 6.61 & 6.57 & 35.8 & 6.09 & 8.58 & 50.0 & 99.5 & 73.7 & 7.66 & 8.86 & 9.22 \\
\bottomrule
\end{tabular}}
\end{table}

\subsection{Comparison with published models}
\label{sec:res-compare}

Table~\ref{tab:compare} compares our results with the published numbers on the same public scans. Our numbers come
from the frozen measurement model, trained without the dataset being scored (leave-one-dataset-out); because these
datasets were part of our development, they influenced our design choices, which favours us.

\begin{table}[t]
\centering
\caption{Comparison with published models on the same public scans (their published numbers; ours from the frozen
measurement model (M) and the pre-specified combination (\MI), each trained without the dataset being scored;
every row answers all scans). Sex: accuracy as reported for
ENHANCE.PET and F1 with male as positive as reported for Spine-Mets-CT-SEG. $n$: scans with an age label; Kikuchi et
al. report 381 Leipzig scans and we have 384, so the scan sets may differ slightly. Subsets A and B each leave out one scan; they are the only two choices that
reproduce the published description of the 54 scans.}
\label{tab:compare}
\footnotesize
\setlength{\tabcolsep}{4pt}
\resizebox{\linewidth}{!}{%
\begin{tabular}{@{}lllrrrrr@{}}
\toprule
Cohort & Model & $n$ & Age (y) & Sex acc. & Sex F1 & Height (cm) & Weight (kg) \\
\midrule
ENHANCE.PET Leipzig & Kikuchi et al.~\cite{kikuchi2026} & 381 & 3.76 & 99.2\% & -- & 4.97 & 3.63 \\
 & Ours (M) & 384 & 5.29 & 97.1\% & -- & 4.56 & 4.96 \\
 & Ours (\MI) & 384 & 4.78 & 98.2\% & -- & 4.93 & 6.28 \\
ENHANCE.PET Careggi & Kikuchi et al.~\cite{kikuchi2026} & 199 & 4.58 & 100\% & -- & 6.35 & 3.32 \\
 & Ours (M) & 199 & 6.09 & 98.0\% & -- & 4.44 & 4.81 \\
 & Ours (\MI) & 199 & 6.38 & 99.5\% & -- & 5.51 & 11.50 \\
Spine-Mets-CT-SEG & \ts{} CNN~\cite{wasserthal2026} & 54 & 5.17 & -- & 0.971 & 4.05 & 4.45 \\
 & \ts{} XGBoost~\cite{wasserthal2026} & 54 & 7.49 & -- & 0.971 & 4.64 & 5.26 \\
 & Ours (M), all 55 & 55 & 6.00 & -- & 0.958 & 6.18 & 9.56 \\
 & Ours (M), subset A & 54 & 5.98 & -- & 0.971 & 6.09 & 9.07 \\
 & Ours (M), subset B & 54 & 5.86 & -- & 0.957 & 6.01 & 8.61 \\
 & Ours (\MI), all 55 & 55 & 5.98 & -- & 0.943 & 5.91 & 8.29 \\
\bottomrule
\end{tabular}}
\end{table}

Height was better than Kikuchi et al.'s on both European cohorts (4.56 vs 4.97~cm and 4.44 vs 6.35~cm) but worse
than both \ts{} models on Spine-Mets-CT-SEG (6.01--6.18 vs 4.05 and 4.64~cm). Age was
1.5~years behind Kikuchi et al.'s on both cohorts and, on Spine-Mets-CT-SEG, 0.7--0.8~years behind the \ts{} network
but 1.5--1.6~years ahead of its trees. Sex accuracy was 2 points behind on the European cohorts; on
Spine-Mets-CT-SEG, F1 was 0.957--0.971 against 0.971, a tie at best. Weight was 1.3~kg behind in Leipzig, 1.5~kg
behind in Careggi, and clearly behind on Spine-Mets-CT-SEG (8.6--9.6~kg against 4.45 and 5.26~kg). The pre-specified
combination (\MI{} rows) narrowed the age gap in Leipzig to 1.0~year and raised sex accuracy, but on the European cohorts it was worse for
weight and height, most of all at Careggi (11.5~kg), for the reason given in Section~\ref{sec:res-dev}; on
Spine-Mets-CT-SEG it was better than M for both (8.29~kg, 5.91~cm). These spine radiotherapy planning scans are mostly
partial: the chest is covered in 31, the pelvis in 34 and the abdomen in 48, and only 6 of 55 cover chest, abdomen
and pelvis. Measurements lose most of the weight signal when the chest or abdomen is missing. With the pre-set rule,
weight was answered on the 29 scans covering both, with 6.63~kg error and almost no bias ($-0.4$~kg), still behind
both published models.

FDG-PET-CT-Lesions offers a further point of reference. Kikuchi et al. also report 4.34~years, 5.98~cm, 4.55~kg and 100\% sex accuracy on
867 scans of the AutoPET part of ENHANCE.PET, which holds the same 1,014 Tübingen studies as FDG-PET-CT-Lesions. On
our 1,010 adult scans of that collection, \MI{} reached 5.52~years, 4.42~cm ($n=869$), 6.26~kg and 99.1\%. The
selection of scans and the label sources differ, so this is context rather than a comparison.

\subsection{Additions after the freeze}
\label{sec:res-postfreeze}

After the freeze we tested two further groups of measurements in development only: rib and vessel markers from 26 rib
and 14 vessel masks, and body composition (fat, soft tissue and bone at seven vertebral levels, with fat under the
skin separated from fat inside the body). With both, the unseen-dataset age error fell from 7.46 to 6.93~years, sex
accuracy rose from 88.4\% to 92.1\%, height was nearly unchanged (4.98 to 4.81~cm), and the average of the weight
members reached 5.34~kg (hybrid alone 5.84~kg; this changes both the inputs and the way members are combined, so
the gain cannot be attributed to the new measurements alone). They were chosen after the freeze, are not part of any tested
result, and are candidates for a later release.

\subsection{Speed}

On a desktop GPU (RTX 4070), the tested system (measurements and image model) took about 9.2~s per scan
(median). In detail, the median time per scan was 5.1~s for the five segmentation models and 8.8~s for the
whole measurement path (90th percentile 37.9~s, of which segmentation 27.0~s); with the markers it was 11.4~s, and 11.8~s with the
markers and the image model together.
The projection took 0.38~s, the image network 0.013~s and the trees 0.1~s, so on a GPU the image model adds less than
half a second. On the same machine's CPU, the measurement path took a median of 128~s; the image model adds about 0.5~s
(projection 0.42~s, network 0.11~s), while the markers, which the tested system does not use, add about 50~s.

\section{Discussion}

We built an estimator of age, sex, height and weight from CT using only openly licensed public CT data, fixed its
configuration before testing, and tested it once on 1,991 PET/CT scans from four collections it had never seen. The
primary system reached 5.2~years for age, 4.4~cm for height, 5.0~kg for weight and 99.2\% for sex. Every choice made
after the test is labelled as such.

\paragraph{How close is an open model?} On public scans also used to test the published models, our age error was
0.7--1.5~years higher than the best published network, sex was 2 points lower on the European cohorts and tied at
best on Spine-Mets-CT-SEG, height was better than Kikuchi et al.'s on both European cohorts, and weight was behind
everywhere and clearly behind on partial scans. These scans were part of our development data, which if anything
favours us. The published models were trained on 57,291 and 128,621 examinations, 10--22 times more than our 5,752 CTs,
and on far more labelled weights and heights (we had 1,194 and 917). How much more data would close the gap is open:
our learning curves flatten for age and sex and still fall slightly for weight, but they are within-dataset curves
from an earlier pipeline and cannot answer this. For age,
the gain from the rib, vessel and body-composition measurements tested after the freeze (7.46 to 6.93~years in
development) suggests that better measurements still help.

\paragraph{Measurements and images.} In development, on the same open data, the measurement model was more accurate
than the projection model on unseen datasets for weight, height and age, and, except for sex, it lost less accuracy than the
projection model when moving from seen to unseen datasets, which fits the general finding that image models degrade
at new sites~\cite{zech2018,yu2022}. The external test did not fully confirm this ranking: the image model was
better for weight (by 0.36~kg) and equal for sex, while the measurements stayed better for height and age. What held
in both settings is that the two branches are complementary. On the external test their weight and height errors
leaned in opposite directions, and for sex they were wrong on different scans, so the pre-specified combination
improved weight and sex significantly. The learned combination is fragile, however: scored in development after the
test, it made weight clearly worse when one of the four weight datasets was held out, because the stacker then had
too few datasets to learn how much to trust the image. With few labelled datasets, a fixed rule may be safer than a
learned one. An equal average improved weight and height on the external test, but it was chosen after seeing the
results and needs confirmation on another unseen dataset; in development it helped only sex.

\paragraph{Failures are visible and fixable.} Because the measurement model is built from named quantities, its
failures can be traced. Trees could not extrapolate body weight to new datasets, which a linear base fixed (10.1 to
5.8~kg in development). Sex failed on scans without chest or pelvis, which the coverage rule caught: in a visual
review of confident sex errors, a third were scans with almost no trunk anatomy, and the rule withheld 9 of these
10. Most of the remaining errors were readings of the chest wall. Weight failed when the abdomen was missing, which
the weight rule caught. No weight model, however, was unbiased on every unseen dataset: trees overestimated
ENHANCE.PET by 8.9~kg in development, and the hybrid underestimated FDG-PET-CT-Lesions by 7~kg on the external test.
We report this rather than switching models after the test.

\paragraph{Bias and regression to the mean.} All estimators shrank toward the training average: the heaviest,
tallest, youngest and oldest patients had the largest errors. For height, this shrinkage explains only about a third
of the 2.6~cm underestimate on the external test; the rest is a constant offset that may come from the labels
(self-reported heights, values rounded to 170 or 180~cm) or from differences between the collections, and we could
not separate these. Users who need estimates at the extremes, for example dose planning in patients above 100~kg,
should not rely on these values alone.

\paragraph{Answering ``unknown''.} Withholding estimates on the basis of the anatomy covered is simple and effective
on partial scans: in development it cut the sex error from 9.8\% to 0.8\% while answering 64\% of scans. On
whole-body PET/CT it withheld few answers, as it should. On partial scans cut from the external test scans, the sex
and age rules separated good from poor estimates, while the weight rule was cautious and withheld estimates that were
not worse than those it gave. Height, which has no coverage rule, lost most on pelvis-only and abdomen-only scans
and needs one. Ranking by confidence (interval width, or the sex probability) helped weight and
sex clearly, age barely and height not at all, and the intervals themselves were too wide to show to users.

\paragraph{Limitations.} A comparison of bone volumes found no test CT that duplicates a development CT, but a
person scanned at another time in a development collection cannot be ruled out, since the collections are
de-identified independently. The data are cancer-heavy, older and mostly from European and US centres. Few datasets carry
weight and height, so these targets rest on few patients and few sites, and the external test has only four
collections, so the uncertainty for a new collection is large (two-level interval 3.4--6.1~kg for weight). Labels are
header or clinical-table values, which contain errors we could only partly detect; PET-header heights in particular
are often rounded or self-reported. The external test is mostly whole-body PET/CT, which is easier than the partial
scans of routine practice; for those, Spine-Mets-CT-SEG with 55 patients is our only test with weight and height, and
it was a development dataset. Our comparison with published models uses their reported numbers, not paired per-scan
tests, and for Spine-Mets-CT-SEG we had to infer which 54 scans were used. The order of freezing and testing rests on
our own development log, which was committed together with the first test results, not on an independent
registration. Some segmentation models were trained on scans from three of the development datasets, which may make
their masks slightly better there. The primary combination was not scored in development before the test, and when scored afterwards it was worse than
the measurements alone for weight and height. The equal-average rule for weight and height, which the released
version uses, and the post-freeze measurements were chosen after the test. The model is for adults only, and it is neither a medical device nor a forensic age estimate.

\paragraph{Future work.} More openly licensed scans with measured weight and height would help most. Training on
partial views cut from whole-body scans, with the true labels kept, could teach the model what each region says about
body size, and give an honest error for each kind of scan; scans planned as partial, rather than cut from whole-body scans,
would test the rules further. The post-freeze additions and the equal-average rule
should be tested on a further unseen dataset, ideally with the configuration registered publicly before testing.

\section{Conclusion}

An estimator of age, sex, height and weight trained only on openly licensed public CT, with its configuration frozen
before testing according to our development log, reached 5.2~years, 4.4~cm, 5.0~kg and 99.2\% on 1,991 PET/CT scans from collections it had never
seen. It trails models trained on far more private data, most clearly for weight on partial scans, and it
underestimates the heaviest and tallest patients: above 100~kg its weight estimates are about 12~kg too low and
should not be used for dosing. It can be used, inspected and retrained by anyone, and the tested system runs on a
CPU in about two minutes per scan. Its
measurement and image branches err in opposite directions and are best used together, and it says ``unknown'' when
the scan cannot support an estimate. We publish the code, the weights, the measurements and a label set for 6,733
public adult CT scans so that others can build on it and compare on identical data.

{\sloppy
\section*{Data and code availability}

\fl{} is part of the open-source \fs{} library (Apache-2.0). The code is available at
\url{https://github.com/pycadd/FennecSeg} and the models evaluated in this paper (version 0.3.0) at
\url{https://huggingface.co/amine0110/fennecseg}; the released version uses the post-hoc combination rule, as its
model card states. The labels, splits and measurements of the 6,733 adult CTs of Table~\ref{tab:data} (each CT once), the
measurement definitions and the frozen configuration are available at the same Hugging Face address. Labels for
FDG-PET-CT-Lesions are not included because of a non-commercial licence on another host; they can be obtained from
TCIA. Images are not redistributed and are available from the sources in Table~\ref{tab:data}.

\section*{Ethics}

This study used only publicly available, de-identified data released by their providers for reuse. No new data were
collected and no ethics approval was required.

\section*{Use and intended purpose}

\fl{} is a research tool. It is not a medical device, its estimates are not a diagnosis, and it is not a forensic
age estimate.

\section*{Acknowledgements}

We thank the providers of the public datasets in Table~\ref{tab:data}, The Cancer Imaging Archive, and the
ENHANCE.PET initiative for making their data openly available.

\section*{Competing interests}

The authors work at PYCAD, which develops the \fs{} and \fl{} software and offers services around it. At the time
of writing, no paid PYCAD product uses the models described here; PYCAD may offer paid products or services based on
them in the future. The models remain under the Apache-2.0 licence.
}

\bibliographystyle{unsrtnat}
\bibliography{references}

\end{document}